\documentclass[letterpaper, 10 pt, journal, twoside]{ieeetran}
\IEEEoverridecommandlockouts

\usepackage{amsmath,amsfonts}
\usepackage{amssymb,amsthm,mathtools}
\usepackage{algorithm}
\usepackage{graphicx}
\usepackage{cite}
\usepackage{bm}
\usepackage{booktabs}
\usepackage[noend]{algpseudocode}
\usepackage{enumitem}
\usepackage{xcolor}
\usepackage{makecell}
\usepackage{hyperref}
\usepackage{tikz}
\usetikzlibrary{arrows.meta,calc,patterns}

\newtheorem{theorem}{Theorem}
\newtheorem{corollary}{Corollary}
\newtheorem{assumption}{Assumption}
\theoremstyle{remark}
\newtheorem{remark}{Remark}

\newcommand{\R}{\mathbb{R}}
\newcommand{\SE}{\mathrm{SE}}
\newcommand{\SO}{\mathrm{SO}}
\newcommand{\Exp}{\mathrm{Exp}}
\newcommand{\Log}{\mathrm{Log}}
\newcommand{\Ad}{\mathrm{Ad}}
\DeclareMathOperator{\tr}{tr}
\DeclareMathOperator{\rk}{rank}
\DeclareMathOperator{\spn}{span}
\DeclareMathOperator{\diagop}{diag}
\newcommand{\bxplus}{\boxplus}
\newcommand{\bxminus}{\boxminus}
\newcommand{\Trr}{T^{r_i}_{r_j}}
\newcommand{\Trrhat}{\hat{T}^{r_i}_{r_j}}
\newcommand{\Trrhatrev}{\hat{T}^{r_j}_{r_i}}
\newcommand{\biasj}{\bm{\delta}^{p}_{j}}
\newcommand{\biasjhat}{\hat{\bm{\delta}}^{p}_{j}}
\newcommand{\tjt}{\tilde{\bm{t}}^{r_j}_{b_j}}
\newcommand{\Rm}{\bm{R}_{\mathrm{m}}}

\begin{document}

\title{Drift-Aware Cooperative Localization on SE(3) for MAV
Swarms}

\author{Bryan Lew, Alexandre Nguyen, Evan Tran, and Siavash Farzan%
\thanks{Manuscript received: July, 23, 2026; revised October, 4, 2026; accepted October, 29, 2026.}
\thanks{This article was recommended for publication by Editor G. Loianno upon evaluation of the Associate Editor and reviewers'
comments. \textit{(Corresponding author: Siavash Farzan.})}
\thanks{The authors are with the Department of Electrical Engineering, California Polytechnic State University, San Luis Obispo, CA 93407, USA. (e-mail: {\tt\footnotesize sfarzan@calpoly.edu})}%
\thanks{Digital Object Identifier (DOI): 10.1109/LRA.2026.3761574}
}

\markboth{IEEE Robotics and Automation Letters. Preprint Version. Accepted October 2026}
{Lew \MakeLowercase{\textit{et al.}}: Drift-Aware Cooperative Localization on SE(3) for MAV Swarms} 

\maketitle

\begin{abstract}
Micro aerial vehicle (MAV) swarms operating in GPS-denied environments require a shared coordinate frame for coordinated flight, formation keeping, and collision avoidance, yet odometry drift can corrupt alignment between vehicles' local frames. This letter presents a drift-aware cooperative localization method that separates constant inter-frame geometry from time-varying translational odometry error. A drift-augmented extended Kalman filter on $\mathrm{SE}(3)\times\mathbb{R}^{3}$ estimates frame transformations and relative position biases, while information-weighted Lie-group consensus establishes a common frame. We characterize the inherent translation–bias ambiguity, establish non-collinearity of reported positions as the condition for local observability of the remaining state, and derive local consensus convergence guarantees. Experiments comprising 45 flights with three Crazyflie nano-quadrotors demonstrate accurate common-frame recovery under sufficient excitation and sustained accuracy with aligned initialization under limited motion. The method reduces drift-induced transform corruption by approximately 15-fold relative to a matched Euclidean baseline, with reductions of 13–27-fold under the tested drift-model mismatches.
\end{abstract}


\section{Introduction and Related Work}\label{sec:intro}

\IEEEPARstart{M}{icro} aerial vehicle (MAV) swarms are attractive
precisely where global positioning is unavailable (e.g., indoors,
underground, and in cluttered urban canyons), settings in which
multi-robot autonomy has moved from demonstration to field deployment
\cite{tranzatto2022cerberus}. Each vehicle then estimates its own
motion with onboard odometry expressed in a private local frame, fixed
wherever that vehicle was initialized, and any collective
behavior (such as formation keeping, collision avoidance, or task
allocation) presupposes that these private frames can be related to
one another \cite{chung2018survey}. Cooperative
localization supplies this agreement from inter-agent measurements.

Distributed extended Kalman filter (EKF) formulations of cooperative
localization date to Roumeliotis and Bekey
\cite{roumeliotis2002distributed}, and subsequent work concentrated on
decentralized fusion under communication constraints
\cite{kia2016cooperative,prabhakar2025decoupled}, including learned
corrections to the filter model \cite{farzan2026ndkf}. Huang
\emph{et al.}\ \cite{huang2011observability} showed that
filter consistency in this problem class is an observability
question; here a three-dimensional
subspace (the translation-bias gauge) is invisible to the
measurements under \emph{any} motion, and an estimator unaware of it
will be confidently wrong. Like most per-edge schemes, our filter bank
neglects inter-edge correlations.

\begin{figure}[!t]
  \centering
  \resizebox{\columnwidth}{!}{
\begingroup
\begin{tikzpicture}[
  x=1mm,y=1mm,
  font=\fontsize{8}{9.5}\selectfont,
  line cap=round,line join=round,
  tip/.style={-{Stealth[length=1.6mm,width=1.15mm]}},
  smalltip/.style={-{Stealth[length=1.1mm,width=.85mm]}},
  truepos/.style={tip,draw=black!45,line width=.5pt},
  meas/.style={tip,draw=black,line width=.6pt},
  report/.style={tip,draw=black,line width=.6pt,dash pattern=on 2.2pt off 1.3pt},
  drift/.style={tip,draw=black,line width=1.05pt},
  xform/.style={-{Stealth[length=1.8mm,width=1.3mm]},draw=black,line width=.8pt},
  trail/.style={draw=black!45,line width=.6pt,dash pattern=on .1pt off 1.1pt},
  small/.style={font=\fontsize{7}{8}\selectfont},
  note/.style={small,text=black!60},
  block/.style={draw=black,line width=.5pt,fill=black!7,rounded corners=.6mm,
    minimum height=8.6mm,align=center,inner sep=1pt,
    font=\fontsize{7.5}{8.6}\selectfont},
  pics/fixedframe/.style={code={
    \fill[pattern=north east lines,pattern color=black!55]
      (-2.4,-1.35) rectangle (2.4,-.55);
    \draw[line width=.5pt] (-2.4,-.55) -- (2.4,-.55);
    \draw[smalltip,line width=.5pt] (0,0) -- (3.3,0);
    \draw[smalltip,line width=.5pt] (0,0) -- (0,3.3);
    \draw[smalltip,line width=.5pt] (0,0) -- (-1.5,1.2);
    \fill (0,0) circle (.55mm);
  }},
  pics/quad/.style={code={
    \draw[line width=1pt] (-3.1,-1) -- (3.1,1) (-3.1,1) -- (3.1,-1);
    \foreach \x/\y in {-3.1/-1,3.1/1,-3.1/1,3.1/-1}
      \draw[line width=.4pt,fill=black!12] (\x,\y) ellipse (1.75mm and .62mm);
    \fill[rounded corners=.3mm] (-.95,-.6) rectangle (.95,.6);
  }},
  pics/ghost/.style={code={
    \draw[blue,line width=.5pt,dash pattern=on 1pt off .8pt]
      (-3.1,-1) -- (3.1,1) (-3.1,1) -- (3.1,-1);
    \foreach \x/\y in {-3.1/-1,3.1/1,-3.1/1,3.1/-1}
      \draw[black!50,line width=.35pt,dash pattern=on 1pt off .8pt,fill=white]
        (\x,\y) ellipse (1.75mm and .62mm);
    \draw[black!50,line width=.4pt,fill=white,rounded corners=.3mm]
      (-.95,-.6) rectangle (.95,.6);
  }}
]
\path[use as bounding box] (0,0) rectangle (88,47.5);

\node[anchor=north west,inner sep=0pt,font=\fontsize{8}{9}\selectfont]
  at (0,47.5) {(a)};

\coordinate (ri) at (9,25);
\coordinate (rj) at (44,24.5);
\coordinate (rk) at (76,25);
\coordinate (bi) at (14,40);
\coordinate (bj) at (40,40.5);
\coordinate (bk) at (78,38);
\coordinate (rep) at (61,42);

\draw[trail] ($(bi)+(-4.6,-.8)$) .. controls +(-3,-.6) and +(1,2.5) .. ++(-8,-6);
\draw[trail] ($(bj)+(-4.6,.6)$) .. controls +(-3,.8) and +(2,-1) .. ++(-9,3.2);
\draw[trail] ($(bk)+(-4.6,-.8)$) .. controls +(-3,-.6) and +(1,2.5) .. ++(-7,-6);

\draw[truepos,shorten <=.8mm,shorten >=1.4mm] (ri) -- (bi);
\draw[truepos,shorten <=.8mm,shorten >=1.4mm] (rj) -- (bj)
  node[pos=.42,anchor=east,inner sep=.8pt,text=black!55] {$\bm t^{r_j}_{b_j}$};
\draw[truepos,shorten <=.8mm,shorten >=1.4mm] (rk) -- (bk);

\draw[meas,shorten <=.8mm,shorten >=1.6mm] (ri) -- (bj)
  node[pos=.47,anchor=south east,inner sep=.6pt,xshift=.3mm] {$\bm z_{ij}$};

\pic at (rep) {ghost};
\node[note,anchor=south,blue] at ($(rep)+(0,1.3)$) {reported};
\draw[report,shorten <=.8mm,shorten >=1.1mm,blue] (rj) -- (rep)
  node[pos=.52,anchor=north west,inner sep=.6pt,xshift=.2mm] {$\tilde{\bm t}^{r_j}_{b_j}$};
\draw[drift,line width=.8pt,shorten <=1.3mm,shorten >=1.1mm,blue] (bj) -- (rep)
  node[pos=.5,anchor=north,inner sep=1pt,yshift=-.2mm,blue] {$\bm\delta_j^{p}(t)$};

\pic at (bi) {quad};
\pic at (bj) {quad};
\pic at (bk) {quad};
\node[anchor=south] at ($(bi)+(0,1.4)$) {$b_i(t)$};
\node[anchor=south] at ($(bj)+(0,1.4)$) {$b_j(t)$};
\node[anchor=south] at ($(bk)+(0,1.4)$) {$b_3(t)$};

\pic at (ri) {fixedframe};
\pic at (rj) {fixedframe};
\pic at (rk) {fixedframe};
\node[anchor=east,inner sep=.5pt] at ($(ri)+(-1.4,2.2)$) {$r_i$};
\node[anchor=east,inner sep=.5pt] at ($(rj)+(-1.4,2.2)$) {$r_j$};
\node[anchor=east,inner sep=.5pt] at ($(rk)+(-1.4,2.2)$) {$r_3$};
\node[note,anchor=north east,inner sep=.5pt] at ($(ri)+(-1.8,-1.5)$) {anchor};

\draw[xform] ($(rj)+(-3,-2.4)$) .. controls +(-7,-4.6) and +(7,-4.6) ..
  ($(ri)+(3,-2.6)$) node[pos=.5,fill=white,inner sep=.7pt]
  {$T^{r_i}_{r_j}$\,{\fontsize{7}{8}\selectfont\color{black!60}constant}};
\draw[xform] ($(rk)+(-3,-2.6)$) .. controls +(-7,-4.6) and +(7,-4.6) ..
  ($(rj)+(3,-2.4)$) node[pos=.5,fill=white,inner sep=.7pt]
  {$T^{r_j}_{r_3}$\,{\fontsize{7}{8}\selectfont\color{black!60}constant}};

\draw[black!30,line width=.4pt] (0,16) -- (88,16);

\node[anchor=north west,inner sep=0pt,font=\fontsize{8}{9}\selectfont]
  at (0,15) {(b)};

\node[block,minimum width=23mm] (ekf)  at (12.5,4.6)
  {Drift-augmented\\$\mathrm{SE}(3)\!\times\!\mathbb R^3$ EKFs};
\node[block,minimum width=19.5mm] (link) at (40.75,4.6)
  {Reciprocal-link\\fusion};
\node[block,minimum width=21.5mm] (con)  at (68.25,4.6)
  {Weighted log-exp\\consensus};

\foreach \b/\lab in {ekf/{$\bm z_{ij},\ \tilde{\bm t}^{r_j}_{b_j}$},
                     link/{$\hat T^{r_j}_{r_i},\ s_{ji}$ from $j$},
                     con/{$X_j,\ j\in\mathcal N_i$}}{
  \draw[smalltip,line width=.5pt] ($(\b.north)+(0,2.1)$) -- (\b.north);
  \node[small,anchor=south,inner sep=.6pt] at ($(\b.north)+(0,2.1)$) {\lab};
}

\draw[smalltip,line width=.5pt] (ekf.east) -- (link.west)
  node[midway,above=-.2mm,small] {$\hat T^{r_i}_{r_j}$}
  node[midway,below=.1mm,small] {$s_{ij}$};
\draw[smalltip,line width=.5pt] (link.east) -- (con.west)
  node[midway,above=-.2mm,small] {$\hat F_{ij}$}
  node[midway,below=.1mm,small] {$w_{ij}$};
\draw[smalltip,line width=.5pt] (con.east) -- ++(3.4,0)
  node[right=-.4mm] {$X_i$};
\end{tikzpicture}%
\endgroup}
  \caption{Overview. (a)~Each agent's reference frame $r_i$ is fixed in the world,
  so the inter-frame transform $\Trr$ is constant; only the body frames $b_i(t)$ move.
  Agent~$i$ measures $\bm z_{ij}$, while agent~$j$'s reported position $\tjt$ (blue,
  dashed) departs from its true position (gray) by the drift $\biasj(t)$. (b)~Per-agent pipeline
  of Algorithm~\ref{alg:main}: one drift-augmented EKF per edge, reciprocal-link fusion,
  and weighted log-exp consensus on the common-frame pose $X_i=T^{r_i}_{c}$, with
  agent~1 as the fixed anchor.}
  \label{fig:overview}
\end{figure}
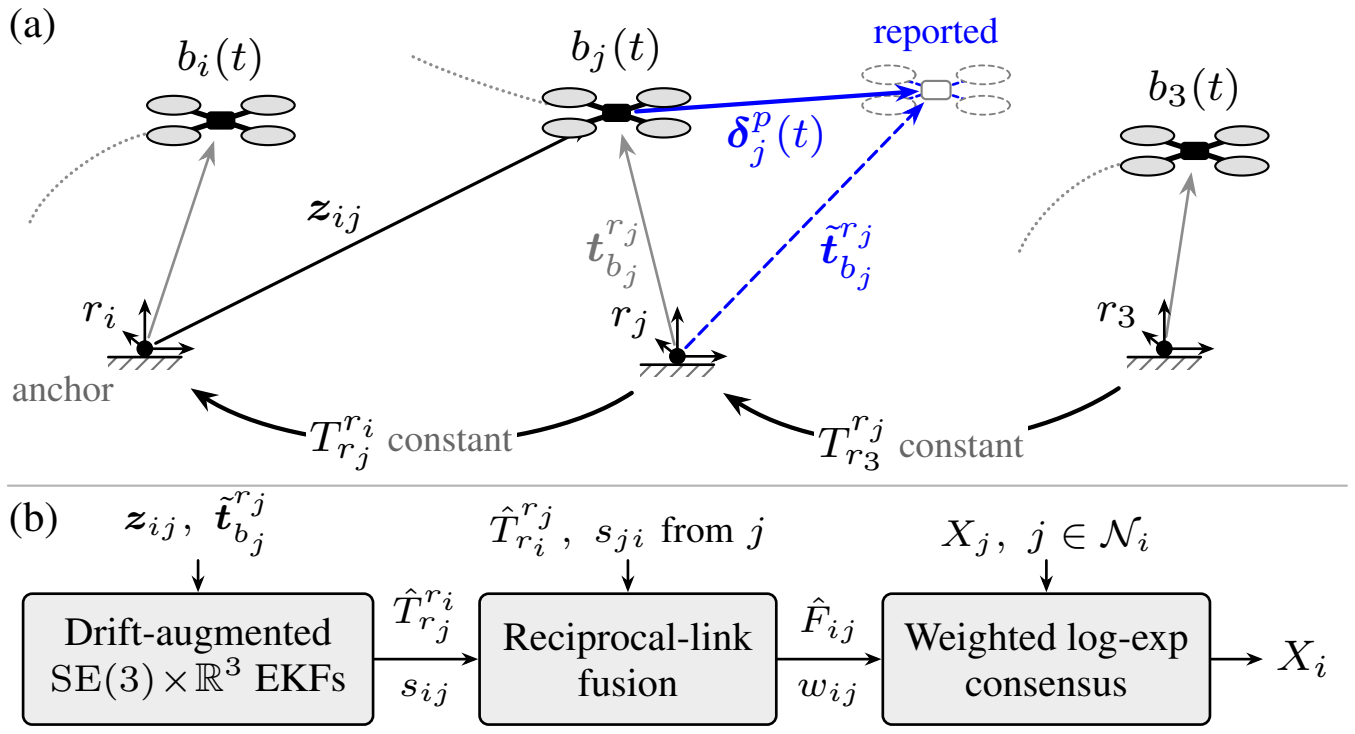

Drift is what makes the frame-alignment problem hard: odometry on
resource-constrained MAVs accumulates error without bound. A
common expedient, inherited from classical formulations in which all
relative states are dynamic
\cite{roumeliotis2002distributed,kia2016cooperative},
is to model the transform between two agents' frames as a
time-varying state whose process noise absorbs this drift. That
choice conflates the \emph{static} geometry of the local frames with
the \emph{dynamic} error of the agents' odometry: it imposes a
process-noise floor on a physically constant quantity and
permits drift to move the common-frame estimate. We instead keep the
inter-frame transform static, represent translational drift
explicitly, and estimate the two components jointly, as illustrated in Fig.~\ref{fig:overview}.

When relative transforms are determinable at all is a classical
nonlinear observability question \cite{hermann1977}: Trawny
\emph{et al.}\ \cite{trawny2010interrobot} and Zhou and Roumeliotis
\cite{zhou2013determining} characterize the range and bearing
combinations from which robot-to-robot transformations can be
recovered. On the systems side,
relative localization for MAV teams spans communication-based ranging
\cite{coppola2018onboard}, ultraviolet-marker vision
\cite{walter2019uvdar}, dedicated infrared-UWB-inertial sensor
packages \cite{xun2023crepes}, tightly fused
visual-inertial-UWB \cite{xu2022omniswarm} and
visual-inertial-range \cite{nguyen2022flexible} pipelines,
collaborative SLAM \cite{xu2024d2slam}, and decentralized
LiDAR-inertial swarm odometry \cite{zhu2025swarmlio2}.
These systems estimate time-varying relative poses or entire
maps from rich sensing, so system-level comparisons would measure
sensing payloads rather than estimation structure. This
paper addresses the complementary estimator-level problem of
recovering a \emph{constant} transform between private odometry frames while
explicitly estimating the drift that corrupts the exchanged
positions, and is therefore evaluated with matched estimator
comparisons on identical measurements and initialization.

Representing pose uncertainty in the tangent space of $\SE(3)$ and
updating multiplicatively is by now standard practice
\cite{sola2018micro,barfoot2014}, and
invariant-filtering theory identifies model classes whose error
dynamics are independent of the linearization point
\cite{barrau2017invariant}. Our
measurement model \eqref{eq:meas} is not group-affine (the bias term
breaks the symmetry) so those stability results do not transfer,
and we analyze observability directly. For fusing the per-edge estimates into a
common frame, Karcher means \cite{moakher2002means} and Riemannian
consensus \cite{sarlette2009consensus} extend Euclidean
consensus to curved spaces; we use an
information-weighted logarithmic update directly on $\SE(3)$.

The central gap is therefore not another relative-sensing pipeline
but the structure assigned to the estimation problem: factoring
sensor drift and inter-frame geometry into separate states keeps
drift innovations from directly moving the estimated frame and
exposes the exact gauge and excitation conditions governing
recoverability.
Our contributions are:
\begin{itemize}[leftmargin=14pt,nosep]
  \item[(i)]
  A structure-preserving cooperative localization formulation on
  $\SE(3){\times}\R^{3}$ that separates the static inter-frame transform
  from dynamic edge-relative translational drift.

  \item[(ii)]
  A complete local observability characterization, including the exact
  three-dimensional translation-bias gauge, the non-collinearity
  condition for quotient identifiability, and a windowed
  quotient Gramian for online reliability assessment.

  \item[(iii)]
  An information-weighted logarithmic consensus update on $\SE(3)$
  with a local graph-dependent convergence guarantee and
  a steady-state error floor determined by the per-edge estimation
  errors.

  \item[(iv)]
  Validation on three Crazyflie nano-quadrotors across nine
  motion scenarios to demonstrate common-frame recovery and an order-of-magnitude reduction in drift-induced transform corruption relative to the Euclidean baseline.
\end{itemize}

\section{Problem Formulation}\label{sec:problem}
\subsection{Notation}
$\SE(3)$ denotes the special Euclidean group with elements
$T=(\bm{R},\bm{p})$, $\bm{R}\in\SO(3)$, $\bm{p}\in\R^{3}$;
$(\cdot)^{\wedge}$ maps $\R^{3}$ (resp.\ $\R^{6}$) to the
corresponding Lie algebra. $\Exp/\Log$
are the capitalized exponential/logarithm between $\R^{6}$ and
$\SE(3)$, $\Ad_T$ the adjoint, and we write
$T\bxplus\bm{\xi}:=T\Exp(\bm{\xi})$ and
$T_1\bxminus T_2:=\Log(T_2^{-1}T_1)$ \cite{sola2018micro}. Covariances
of group-valued estimates live in the tangent space at the estimate
\cite{barfoot2014}.
For transforms within a common logarithmic neighborhood, we define
the local left-invariant discrepancy
$d_{\bm W}(T_1,T_2):=\|\Log(T_2^{-1}T_1)\|_{\bm W}$, where
$\|\cdot\|_{\bm W}$ is the norm induced by a symmetric
positive-definite matrix $\bm W$ on the tangent coordinates.
Superscripts name the frame of expression, subscripts the point or frame
expressed; tildes mark reported quantities, and hats mark estimates.

\subsection{Frames and the Constant Inter-Frame Transform}
Let $\mathcal{V}=\{1,\dots,N\}$ index the agents and
$\mathcal{G}=(\mathcal{V},\mathcal{E})$ the communication graph with
neighborhoods $\mathcal{N}_i$. Each agent $i$ carries a local
reference frame $r_i$, fixed in the world at mission start (wherever
odometry was initialized), and a moving body frame $b_i(t)$. Because
$r_i$ and $r_j$ are both world-fixed, the inter-frame transform
$\Trr\in\SE(3)$ is \emph{constant} for the mission duration; what
evolves, and drifts, is each agent's \emph{belief} about its own
motion within its frame. A random-walk model of $\Trr$ whose
process noise absorbs the drift is retained as the
\emph{Euclidean baseline} (Remark~\ref{rmk:baselinefilter}).

\subsection{Odometry Drift Model}
Agent $j$ reports its body pose in $r_j$ from onboard odometry. For
the translational component that enters the inter-agent measurement,
the report deviates from the true position by an accumulated bias,
\begin{equation}\label{eq:selfreport}
  \tjt(k) \;=\; \bm{t}^{r_j}_{b_j}(k) + \biasj(k),
\end{equation}
where $\bm{t}^{r_j}_{b_j}(k)$ is the true body position, $\tjt(k)$
the reported one, and the bias $\biasj\in\R^{3}$ evolves as a random
walk,
\begin{equation}\label{eq:biaswalk}
  \biasj(k{+}1)=\biasj(k)+\bm{w}^{\delta}(k),\quad
  \bm{w}^{\delta}\!\sim\!\mathcal{N}(\bm 0,\bm{Q}^{\delta}).
\end{equation}
Translational bias dominates over mission-length horizons on
nano-quadrotors whose odometry relies on a downward-facing
optical-flow deck; heading drift is comparatively slow and is left
outside the state.

\subsection{Inter-Agent Measurements}
Agent $i$ observes the position of agent $j$'s body expressed in
$r_i$,
\begin{equation}\label{eq:meas}
  \bm{z}_{ij}(k)=\bm{R}^{r_i}_{r_j}\bigl(\tjt(k)-\biasj(k)\bigr)
  +\bm{p}^{r_i}_{r_j}+\bm{v}_{ij}(k),
\end{equation}
with measurement noise $\bm{v}_{ij}\!\sim\!\mathcal{N}(\bm 0,\Rm)$,
and receives the
self-report $\tjt(k)$ over the network; the source of $\bm{z}_{ij}$
(UWB with bearing, vision, or, as in Sec.~\ref{sec:setup}, synthesis
from an external reference) does not change \eqref{eq:meas}. If agent $i$'s own expression of
$\bm{z}_{ij}$ in $r_i$ carries a slowly varying translational error
$\bm{d}_i$, it folds into the same state: adding $\bm{d}_i$ to
\eqref{eq:meas} is equivalent to replacing $\biasj$ by
$\biasj-\bm{R}^{r_j}_{r_i}\bm{d}_i$, so $\biasj$ is properly read as
the edge's \emph{relative} translational drift and the analysis
below covers both agents' drift at once.

\subsection{Augmented State and Process Model}
For each edge $(i,j)\in\mathcal{E}$ define
$\mathcal{X}_{ij}(k):=\bigl(\Trr,\;\biasj(k)\bigr)\in\SE(3)\times\R^{3}$
with process model
\begin{equation}\label{eq:process}
\begin{aligned}
  \Trr(k{+}1)&=\Trr(k)\bxplus\bm{w}^{T}(k), &
  \bm{w}^{T}&\!\sim\!\mathcal{N}(\bm 0,\bm{Q}^{T}),\\
  \biasj(k{+}1)&=\biasj(k)+\bm{w}^{\delta}(k), &
  \bm{w}^{\delta}&\!\sim\!\mathcal{N}(\bm 0,\bm{Q}^{\delta}),
\end{aligned}
\end{equation}
where $\bm{Q}^{T}$ is a small regularization (the transform is
physically constant) and $\bm{Q}^{\delta}$ carries the odometry-bias
innovation.

\section{Drift-Augmented $\SE(3)$ EKF}\label{sec:ekf}

Each agent maintains one filter per incident edge (Fig.~\ref{fig:overview}(b)). Errors are
represented in $\R^{9}$, as shown in \eqref{eq:error}.
Since \eqref{eq:process} is tangent-space additive, prediction leaves
the estimate unchanged and
$\bm{P}_{ij}\!\leftarrow\!\bm{P}_{ij}+\bm{Q}$ with
$\bm{Q}:=\diagop(\bm{Q}^{T},\bm{Q}^{\delta})$.
\begin{equation}\label{eq:error}
  \bm{\xi}_{ij}:=
  \begin{bmatrix}\Log\!\bigl({\Trrhat}{}^{-1}\,\Trr\bigr)\\[0pt]
  \biasj-\biasjhat\end{bmatrix}\in\R^{9},
  \quad
  \bm{P}_{ij}:=\mathbb{E}\bigl[\bm{\xi}_{ij}\bm{\xi}_{ij}^{\top}\bigr].
\end{equation}

With the perturbation chart
$\bm{R}=\hat{\bm{R}}\Exp(\bm\phi^{\wedge})$,
$\bm{p}=\hat{\bm{p}}+\hat{\bm{R}}\bm\rho$,
$\biasj=\biasjhat+\Delta\bm\delta$, and the \emph{regressor}
$\bm{a}(k):=\tjt(k)-\biasjhat$,
the measurement Jacobian follows in three steps. First,
substituting the chart into \eqref{eq:meas},
\begin{equation*}
  \bm{z}=\hat{\bm{R}}\,\Exp(\bm\phi^{\wedge})(\bm{a}-\Delta\bm\delta)
  +\hat{\bm{p}}+\hat{\bm{R}}\bm\rho+\bm{v}.
\end{equation*}
Second, expanding
$\Exp(\bm\phi^{\wedge})=\bm{I}+\bm\phi^{\wedge}+O(\|\bm\phi\|^{2})$
and subtracting the predicted measurement
$\hat{\bm{R}}\bm{a}+\hat{\bm{p}}$, the residual is\looseness=-1
\begin{equation*}
  \tilde{\bm{y}}=\hat{\bm{R}}\bm\phi^{\wedge}\bm{a}
  +\hat{\bm{R}}\bm\rho-\hat{\bm{R}}\Delta\bm\delta+\bm{v}
  +O\bigl(\|\bm\phi\|\|\Delta\bm\delta\|+\|\bm\phi\|^{2}\bigr),
\end{equation*}
where the product $\bm\phi^{\wedge}\Delta\bm\delta$ is second order.
Third, $\bm\phi^{\wedge}\bm{a}=-\bm{a}^{\wedge}\bm\phi$ turns the
first term into $-\hat{\bm{R}}\bm{a}^{\wedge}\bm\phi$, so collecting
the coefficients of $(\bm\phi,\bm\rho,\Delta\bm\delta)$ gives
\begin{equation}\label{eq:H}
  \bm{H}(k)=\bigl[\,-\hat{\bm{R}}\,\bm{a}(k)^{\wedge}\;\;\;
  \hat{\bm{R}}\;\;\;-\hat{\bm{R}}\,\bigr]\in\R^{3\times 9}.
\end{equation}
The update is applied multiplicatively on the group,
\begin{subequations}\label{eq:update}
\begin{align}
  \tilde{\bm{y}} &= \bm{z}_{ij}(k)-\bigl(\hat{\bm{R}}\bm{a}(k)+\hat{\bm{p}}\bigr), \qquad \Delta\bm{\xi} = \bm{K}\tilde{\bm{y}},\\
  \bm{S} &= \bm{H}\bm{P}_{ij}\bm{H}^{\top}+\Rm,\qquad
  \bm{K} = \bm{P}_{ij}\bm{H}^{\top}\bm{S}^{-1},\\
  \Trrhat &\leftarrow \Trrhat\,\Exp\!\bigl(\Delta\bm{\xi}_{[1:6]}\bigr),
  \qquad
  \biasjhat \leftarrow \biasjhat+\Delta\bm{\xi}_{[7:9]},\label{eq:retract}\\
  \bm{P}_{ij} &\leftarrow
  (\bm{I}-\bm{K}\bm{H})\bm{P}_{ij}(\bm{I}-\bm{K}\bm{H})^{\top}
  +\bm{K}\Rm\bm{K}^{\top}.
\end{align}
\end{subequations}

\begin{remark}[Matched Euclidean random-walk baseline]
\label{rmk:baselinefilter}
To isolate the effect of the state decomposition, the baseline
parameterizes the
inter-frame transform in an axis-angle and translation chart on
$\R^{6}$, models the transform as a random walk whose process noise
absorbs odometric drift, applies additive EKF corrections, and fuses
estimates through component-wise averaging followed by SVD projection
onto $\SO(3)$. Freezing $\biasj\equiv\bm 0$ in
\eqref{eq:meas} through \eqref{eq:update} produces the
bias-free manifold estimator; the two alternatives
separate the benefit of the drift state from the effects of
Lie-group updating and consensus.
\end{remark}
The complete per-agent iteration, including the consensus stage of
Sec.~\ref{sec:consensus}, is Algorithm~\ref{alg:main} (Fig.~\ref{fig:overview}(b)).
Each endpoint of a link computes an information score
$s_{ij}:=f(\tr([\bm P_{ij}]_{T}^{-1}))$ from the transform block
$[\bm P_{ij}]_{T}$ of its covariance, where
$f:\R_{>0}\rightarrow[\underline w,\overline w]$
is continuous and nondecreasing and
$0<\underline w\le\overline w<\infty$.
For general graphs the endpoints exchange estimates and scores
(line~\ref{ln:exchange}), use the symmetric shared weight
$w_{ij}=\min\{s_{ij},s_{ji}\}$ (line~\ref{ln:weights}), and, for
consensus only, reconcile the two directional estimates of a link by
their log-exp midpoint $\hat F_{ij}$ (line~\ref{ln:fuse}), so that
$\hat F_{ji}=\hat F_{ij}^{-1}$. An uninitialized follower adopts
$X_i=\hat F_{ij}X_j$ from its initialized neighbor with the smallest
covariance trace (line~\ref{ln:treeinit}), which grows a spanning tree
from the anchor without prescribing one, and thereafter averages over
its initialized neighbors $\mathcal N_i^{+}$
(Remark~\ref{rmk:assumptions}). One short message (a 6-DoF pose and a
scalar) is exchanged per neighbor per step, so per-agent communication is
$O(\deg i)$ and one round costs $O(|\mathcal E|)$ for any team size;
the number of rounds and the attained accuracy depend on topology
(Sec.~\ref{sec:scalability}).

\begin{algorithm}[b]
\caption{Drift-compensated cooperative localization on $\SE(3)$
(agent $i$, step $k$)}
\label{alg:main}
\begin{algorithmic}[1]
\Require per-edge priors; $\bm{Q},\Rm$; $\alpha$; $K_{\mathrm{b}}$; fixed anchor $X_1$
\For{each neighbor $j\in\mathcal{N}_i$}
  \State collect $\bm{z}_{ij}(k)$, $\tjt(k)$;\;
         $\bm{P}_{ij}\gets\bm{P}_{ij}+\bm{Q}$ \Comment{predict}
  \State $\bm{a}\gets\tjt(k)-\biasjhat$;\;
         $\bm{H}\gets[\,-\hat{\bm{R}}\bm{a}^{\wedge}\;\;\hat{\bm{R}}\;\;-\hat{\bm{R}}\,]$
  \State residual, gain, retraction, and Joseph update \eqref{eq:update}
  \State $s_{ij}\gets f(\tr([\bm P_{ij}]_{T}^{-1}))$;\;
         exchange $(\Trrhat,s_{ij})$ with $j$\label{ln:exchange}
  \State $\hat F_{ij}\gets\Trrhat\Exp\!\bigl(\tfrac12\Log(\Trrhat{}^{-1}(\Trrhatrev)^{-1})\bigr)$\label{ln:fuse}
  \State $w_{ij}\gets\min\{s_{ij},s_{ji}\}$\label{ln:weights}
\EndFor
\State $w_{ii}\gets\max_{j\in\mathcal N_i}w_{ij}$;\;
       $\mathcal N_i^{+}\gets\{j\in\mathcal N_i: X_j\ \text{initialized}\}$
\If{$i\neq1$, $k\ge K_{\mathrm{b}}$, and $X_i$ is unset}
  \State \textbf{if} $\mathcal N_i^{+}{\neq}\emptyset$:
         $X_i{\gets}\hat F_{ij}X_j$ for $j{=}\arg\min_{l\in\mathcal N_i^{+}}\tr\bm P_{il}$\label{ln:treeinit}
\ElsIf{$i\neq1$ and $k>K_{\mathrm{b}}$}
  \State $\boldsymbol{\tau}_i \leftarrow \alpha\,\frac{\sum_{j\in\mathcal{N}_i^+} w_{ij}\,\mathrm{Log}\big(X_i^{-1}\hat{F}_{ij}X_j\big)}{w_{ii}+\sum_{j\in\mathcal{N}_i^+} w_{ij}}$;\,
        $X_i\gets X_i\,\Exp(\bm{\tau}_i)$
        
\EndIf
\State broadcast $X_i$ if initialized
\end{algorithmic}
\end{algorithm}

\section{Observability Analysis}\label{sec:obs}
When can the data distinguish frame misalignment from neighbor drift?
Over a window $\{k_1,\dots,k_K\}$, with the Jacobians evaluated
at one fixed estimate, the (constant-state) observability
matrix and information Gramian are

\noindent\begin{equation}\label{eq:OK}
  \mathcal{O}_K\,{:=}{\small\begin{bmatrix}\bm{H}(k_1)\\[-2pt] {\vdots}\\[-2pt] \bm{H}(k_K)\end{bmatrix}}
  \!\in\!\R^{3K\times 9},
  \,
  \bm{\mathcal{W}}_K\,{:=}\sum_{s=1}^{K}\bm{H}(k_s)^{\top}\Rm^{-1}\bm{H}(k_s).
\end{equation}
Define the pairwise excitation differences
\begin{equation}\label{eq:Xi}
  \Xi_K:=\bigl\{\tjt(k_a)-\tjt(k_b):a,b\in\{1,\dots,K\}\bigr\}\subset\R^{3},
\end{equation}
and $r:=\dim\spn\Xi_K\in\{0,1,2,3\}$. Since $\biasjhat$ is constant
across the window, $\bm{a}(k_a)-\bm{a}(k_b)=\tjt(k_a)-\tjt(k_b)$, so
$\Xi_K$ equals the set of regressor differences.

\begin{theorem}[Observability of the drift-augmented state]\label{thm:obs}
Let $\mathcal{K}_0:=\{(\bm 0,\bm c,\bm c):\bm c\in\R^{3}\}\subset\R^{9}$.
For every window and every input sequence:
\begin{enumerate}[leftmargin=*]
\item[(i)] \textit{(Structural gauge)}
$\mathcal{K}_0\subseteq\ker\mathcal{O}_K$, hence
$\rk\mathcal{O}_K\le 6$. $\mathcal{K}_0$ is the tangent lift of the
$r_j$-origin gauge
$(\bm{R},\bm{p},\bm{\delta})\mapsto(\bm{R},\,\bm{p}+\bm{R}\bm{c},\,
\bm{\delta}+\bm{c})$, under which \eqref{eq:meas} is invariant.
\item[(ii)] \textit{(Quotient observability)} On the quotient
$\mathcal{Q}:=\R^{9}/\mathcal{K}_0\cong\R^{6}$ with coordinates
$(\bm\phi,\bm{q}_0)$, $\bm{q}_0:=\bm\rho-\Delta\bm\delta$, the induced
map $\bar{\mathcal{O}}_K$ has full rank $6$ \emph{if and only if}
$\Xi_K$ contains two linearly independent vectors ($r\ge 2$);
equivalently, the reported positions $\{\tjt(k)\}$ in the window are
not collinear.
\item[(iii)] \textit{(Kernel dimension)}
$\dim\ker\mathcal{O}_K=3+\kappa(r)$ with $\kappa(3)=\kappa(2)=0$,
$\kappa(1)=1$, $\kappa(0)=3$.
\end{enumerate}
\end{theorem}

\begin{proof}
(i) From \eqref{eq:H},
$\bm{H}(k)\,[\bm 0;\bm c;\bm c]=\hat{\bm{R}}\bm{c}-\hat{\bm{R}}\bm{c}
=\bm 0$ for every $k$; invariance of \eqref{eq:meas} under the gauge
map is the identity
$\bm{R}(\tilde{\bm{t}}-(\bm\delta+\bm{c}))+(\bm{p}+\bm{R}\bm{c})
=\bm{R}(\tilde{\bm{t}}-\bm\delta)+\bm{p}$. \\
(ii)--(iii) Fix the gauge $\Delta\bm\delta=\bm 0$ so that
$\bm\rho=\bm{q}_0$; the induced rows are
$\bar{\bm{H}}(k)=[-\hat{\bm{R}}\bm{a}(k)^{\wedge}\;\;\hat{\bm{R}}]$,
and left-multiplication by $\hat{\bm{R}}^{\top}$ preserves rank. A pair
$(\bm\phi,\bm{q}_0)$ lies in $\ker\bar{\mathcal{O}}_K$ iff
$\bm{a}(k)^{\wedge}\bm\phi=\bm{q}_0$ for all $k$. The right-hand side
is constant, so differencing any two constraints gives
$\bm{w}^{\wedge}\bm\phi=\bm 0$, i.e.\ $\bm\phi\parallel\bm{w}$, for
every $\bm{w}\in\Xi_K$. Three cases remain:
\begin{itemize}[leftmargin=*,nosep]
\item $r\ge 2$: two independent differences force
$\bm\phi=\bm 0$ and then $\bm{q}_0=\bm{a}(k_1)^{\wedge}\bm 0=\bm 0$;
the quotient kernel is trivial.
\item $r=1$ with unit direction $\bm{u}$:
$\bm\phi=t\bm{u}$ satisfies every constraint with
$\bm{q}_0=t\,\bm{a}(k_1)^{\wedge}\bm{u}$, and no
$\bm\phi\not\parallel\bm{u}$ does; the quotient kernel is
$\spn\{(\bm{u},\bm{a}(k_1)^{\wedge}\bm{u})\}$, dimension $1$.
\item $r=0$: $\bm{a}(k)\equiv\bm{a}(k_1)$, and every $\bm\phi$ pairs
with $\bm{q}_0=\bm{a}(k_1)^{\wedge}\bm\phi$; dimension $3$.
\end{itemize}
Adding $\dim\mathcal{K}_0=3$ gives (iii).
\end{proof}

The invariance identity in (i) is exact, so $\mathcal{K}_0$ is a
symmetry of the nonlinear measurement model itself: translation
enters \eqref{eq:meas} only through $\bm p-\bm R\bm\delta$, so the data
alone cannot apportion an offset between transform and bias. The model
supplies the apportionment: the prior splits the initial offset
(Sec.~\ref{sec:regimes}), and because the frames are world-fixed
($\bm Q^{T}$ is a regularization only), later changes are attributed
to drift; Sec.~\ref{sec:driftinj} quantifies this choice.
The rank result concerns the constant-state window.

\begin{corollary}[Gauge information and quotient covariance]
\label{cor:gauge}
Let the prior satisfy $\bm P(0)\succ\bm 0$ and let $\bm Q\succeq\bm 0$.
Let $\bm\Pi_{\mathcal Q}\in\R^{6\times9}$ be any full-row-rank
quotient map satisfying
$\ker\bm\Pi_{\mathcal Q}=\mathcal K_0$. Then:
(a)~the filter never gains information along the structural gauge:
$\bm v^{\top}\bm P(k)^{-1}\bm v\le\bm v^{\top}\bm P(0)^{-1}\bm v$
for every $\bm v\in\mathcal K_0$; and
(b)~suppose the induced quotient process covariance satisfies
\(
\bm\Pi_{\mathcal Q}\bm Q
\bm\Pi_{\mathcal Q}^{\top}\succ\bm 0,
\)
and suppose every window of length $T$ contains two excitation
differences $\bm w_1,\bm w_2$ satisfying
$\|\bm w_1\times\bm w_2\|\ge c_{\mathrm{PE}}>0$, with bounded
regressors $\sup_k\|\bm a(k)\|\le D_a<\infty$.
Then the quotient subsystem is uniformly completely observable and
its covariance remains uniformly bounded above and below.
\end{corollary}

\begin{proof}
(a) In information form the update is
$\bm\Lambda\leftarrow\bm\Lambda+\bm{H}^{\top}\Rm^{-1}\bm{H}$, and
$\bm{H}(k)\bm{v}=\bm 0$ by Theorem~\ref{thm:obs}(i), so
$\bm{v}^{\top}\bm\Lambda\bm{v}$ is unchanged by measurements;
prediction maps $\bm\Lambda\mapsto(\bm\Lambda^{-1}+\bm{Q})^{-1}
\preceq\bm\Lambda$, so it cannot increase either.
(b) In gauge-fixed coordinates $\bm{x}=(\bm\phi,\bm{q}_0)$ the rows
give $\|\bar{\bm{H}}(k)\bm{x}\|=\|\bm{q}_0-\bm{a}(k)\times\bm\phi\|$.
The parallelogram inequality on the row pairs realizing
$\bm{w}_1,\bm{w}_2$ bounds the window sum
$S(\bm{x}):=\sum_{k}\|\bm{q}_0-\bm{a}(k)\times\bm\phi\|^{2}$ below by
$c_{\mathrm{PE}}^{2}\|\bm\phi\|^{2}/(32D_a^{2})$, any single row adds
$S(\bm{x})\ge\tfrac12\|\bm{q}_0\|^{2}-D_a^{2}\|\bm\phi\|^{2}$, and
combining the two gives $S(\bm{x})\ge\beta\|\bm{x}\|^{2}$ with an
explicit $\beta(c_{\mathrm{PE}},D_a)>0$, while
$\|\bar{\bm{H}}(k)\|^{2}\le 1+D_a^{2}$ bounds the Gramian
above: uniform complete observability. With $\bm{Q}\succ0$ on the
quotient (uniform complete controllability), the standard bounds
\cite{anderson2012} give
$\bm 0\prec\underline{\bm{P}}\preceq\bm{P}_{\mathcal{Q}}(k)\preceq
\overline{\bm{P}}\prec\infty$.\looseness=-1
\end{proof}

\begin{remark}[Excitation strength and the empirical regimes]\label{rmk:gramian}
Structural observability is binary; estimation accuracy is not.
By Theorem~\ref{thm:obs}(i), $\bm{\mathcal{W}}_K$ has three
structural zero eigenvalues for every trajectory, so conditioning is
measured on the observable quotient: with the gauge-fixed rows
$\bar{\bm H}(k)$ from the proof of Theorem~\ref{thm:obs},
$\mu_K:=\lambda_{\min}\bigl(\sum_{s=1}^{K}\bar{\bm H}(k_s)^{\top}
\Rm^{-1}\bar{\bm H}(k_s)\bigr)$. Information about the rotational error $\bm\phi$ enters through
$\bm{a}(k)^{\wedge\top}\bm{a}(k)^{\wedge}$, so $\mu_K$ grows with
the \emph{squared spread} of the reported
positions: weak excitation yields a near-singular quotient Gramian even at full rank.
First, conditioning:
across the hardware campaign the windowed follower-edge
$\mu_K$ orders the seven offset-start
scenarios by steady-state accuracy almost perfectly (Spearman
$\rho=-0.96$; $-0.73$ over all nine), and the stationary scenario
scores three orders of magnitude
below the excited runs. Since $\Xi_K$ and
$\mu_K$ depend only on received self-reports and the
current estimate, this gate is computable in situ, without ground
truth.
Second, linearization: initial heading
offsets of $90^{\circ}$ or more place the filter far outside the
small-error regime in which \eqref{eq:H} is valid (and outside the
neighborhood required by Theorem~\ref{thm:consensus}), which produces
biased fixed points rather than slow convergence; together these
predict the three regimes of Sec.~\ref{sec:regimes}.\looseness=-1
\end{remark}

\section{Information-Weighted Logarithmic Consensus}
\label{sec:consensus}

Let $X_i(k):=T^{r_i}_{c}(k)\in\SE(3)$ denote the pose of the common
frame $c$ expressed in agent $i$'s local frame $r_i$. The leader
estimate $X_1$ is held fixed. Each follower applies one
information-weighted log-exp consensus step toward the candidates
$\hat F_{ij}(k)X_j(k)$, $j\in\mathcal N_i$,
\begin{multline}\label{eq:onestep}
  X_i(k+1)=X_i(k)\Exp\!\left(\bm{\tau}_i(k)\right),\\
  \bm{\tau}_i(k)=
  \alpha
  \frac{
  \sum_{j\in\mathcal{N}_i}
  w_{ij}\Log\!\left(
  X_i^{-1}\hat F_{ij}X_j
  \right)}
  {w_{ii}+\sum_{j\in\mathcal{N}_i}w_{ij}},
\end{multline}
where $\hat F_{ij}$ is the transform agent $i$ uses for link
$(i,j)$: the reciprocal link of Algorithm~\ref{alg:main}, or the raw
estimate $\Trrhat$ in the live flights (Sec.~\ref{sec:setup}).
Near $X_i=\bm I_4$, with uniform weights and $\alpha=1$,
\eqref{eq:onestep} agrees to first order with the baseline's
component-wise averaging.

Let $\bm{L}_{w}(k)$ be the weighted graph Laplacian built from the
$w_{ij}(k)$, with weighted degrees
$d_i^w=\sum_{j\in\mathcal{N}_i}w_{ij}$, and define
$\bm{\Gamma}_{w}(k):=\operatorname{diag}(w_{ii}+d_i^w)^{-1}$ and
$\hat{\bm L}(k):=\bm{\Gamma}_{w}(k)\bm L_w(k)$.
Because agent~1 is fixed, the grounded normalized Laplacian
$\hat{\bm L}_{\mathrm g}(k){}=\bm\Gamma_{w,\mathcal F}\bm L_{w,\mathrm g}$
is the principal block of $\hat{\bm L}(k)$ on the followers
$\mathcal{F}:=\mathcal{V}\setminus\{1\}$ (subscripts
$\mathcal F$ and $\mathrm g$ denote follower blocks), retaining the
anchor-edge contributions in the follower degrees; on a connected
graph it is positive stable. Define
$\lambda_{\mathrm g}^{\star}:=\inf_k\lambda_{\min}(\hat{\bm L}_{\mathrm g}(k))>0$
and
$\lambda_{\max}^{\star}:=\sup_k\lambda_{\max}(\hat{\bm L}_{\mathrm g}(k))<\infty$
(by the weight bounds of Assumption~\ref{ass:consensus}(d)) and, for
$\alpha$ satisfying Assumption~\ref{ass:consensus}(e),
$\rho^{\star}:=\sup_k\max_{\lambda\in\sigma(\hat{\bm L}_{\mathrm g}(k))}|1-\alpha\lambda|<1$.

Fix a \emph{consistent family} $\{X_i^{*}\}$, i.e.,
$X_i^{*-1}\,\Trr\,X_j^{*}=\bm{I}_4$ on every edge, anchored at the
leader ($X_1^{*}:=X_1$), and define error coordinates
$\bm{\omega}_i(k):=\Log\bigl(X_i^{*-1}X_i(k)\bigr)\in\R^{6}$, with
$\bm{\omega}_{\mathcal F}(k)$ the stacked follower coordinates.
With $\bm M(k):=\bm\Gamma_{w,\mathcal F}(k)^{-1}\otimes\bm W$,
the stacked disagreement and the edge disagreement are
\begin{equation}\label{eq:V}
\begin{aligned}
  a_k&{}:=\left\|\bm{\omega}_{\mathcal F}(k)\right\|_{\bm M(k)},
  \qquad \mathcal{D}(k):=a_k^{2},\\
  V(k)&:=\tfrac12\!\!\sum_{(i,j)\in\mathcal{E}}\!
  \bigl\|\Log\bigl(X_i^{-1}\Trr X_j\bigr)\bigr\|_{\bm{W}}^{2}.
\end{aligned}
\end{equation}
Write the errors of the transforms used by consensus as
$\hat F_{ij}(k)=\Trr\,\Exp(\bm{e}_{ij}(k))$.

\begin{assumption}\label{ass:consensus}
(a)~$\mathcal G$ is fixed, connected, and undirected;
(b)~$\|\bm{e}_{ij}(k)\|_{\bm{W}}\le\varepsilon_*$ on every
directed edge, for all $k$;
(c)~there is a neighborhood of the consistent family in which
principal logarithms are unique and the adjoint and
Baker--Campbell--Hausdorff (BCH) remainders are uniformly bounded;
(d)~the weights are symmetric and bounded,
$w_{ij}(k)=w_{ji}(k)$ and
$w_{ij}(k),w_{ii}(k)\in[\underline w,\overline w]$;
(e)~$\alpha\in\bigl(0,\,2/\lambda_{\max}^{\star}\bigr)$;
(f)~the weight-induced norms vary slowly: for some $\chi\ge1$,
\(
\|\bm z\|_{\bm M(k+1)}\le\chi\|\bm z\|_{\bm M(k)}
\)
for all $\bm z$ and $k$, and
$q:=\chi\rho^\star<1$.
\end{assumption}

\begin{theorem}[Local consensus bound]\label{thm:consensus}
Under Assumption~\ref{ass:consensus} there exist constants
$b,c,r_0>0$, depending on the graph, the weight bounds, $\alpha$,
$\chi$, and the consistent family, such that the following holds.
Choose $0<r\le r_0$ with $cr\le(1-q)/6$ and set
$\bar q:=(1+q)/2$, $B:=b+cr$. If
\begin{equation}\label{eq:smallness}
  a_0\le r,\qquad \varepsilon_*\le r,\qquad
  B\varepsilon_*\le(1-\bar q)\,r,
\end{equation}
then for all $k\ge 0$:
(i)~$a_k\le r$, so every iterate remains in the neighborhood of
Assumption~\ref{ass:consensus}(c);
(ii)~
\begin{equation}\label{eq:contraction}
  a_k\;\le\;\bar q^{\,k}a_0+\frac{B\varepsilon_*}{1-\bar q}\,
  \bigl(1-\bar q^{\,k}\bigr);
\end{equation}
(iii)~consequently
$\limsup_{k\to\infty}\mathcal{D}(k)\le(B\varepsilon_*/(1-\bar q))^{2}$
and $\limsup_{k\to\infty}V(k)\le C'\varepsilon_*^{2}$ for a constant
$C'$, and for
$\varepsilon_*=0$ the consensus is geometric,
$\mathcal{D}(k)\le\bar q^{\,2k}\mathcal{D}(0)$.
\end{theorem}

\begin{proof}
\emph{Step 1 (one step in local coordinates}).
Write $X_i=X_i^{*}\Exp(\bm\omega_i)$. Since
$\Exp(\bm{e})X=X\Exp(\Ad_{X^{-1}}\bm{e})$ and $\{X_i^{*}\}$ is
consistent,
\begin{equation*}
  X_i^{-1}\hat F_{ij}X_j=\Exp(-\bm\omega_i)\Exp(\bm\omega_j)
  \Exp(\tilde{\bm{e}}_{ij}),
\end{equation*}
where $\tilde{\bm{e}}_{ij}:=\Ad_{X_j^{-1}}\bm{e}_{ij}$ satisfies
$\|\tilde{\bm{e}}_{ij}\|_{\bm{W}}\le C_{\Ad}\varepsilon_*$ in the
neighborhood of (c). There the BCH expansion gives
\begin{gather*}
  \Log(X_i^{-1}\hat F_{ij}X_j)
  =\bm\omega_j-\bm\omega_i+\tilde{\bm{e}}_{ij}+\bm{r}_{ij},\\
  \|\bm{r}_{ij}\|_{\bm{W}}\le
  C_{\mathrm{B}}(\|\bm\omega_i\|+\|\bm\omega_j\|+\varepsilon_*)^{2},
\end{gather*}
and
$\Log(\Exp(\bm\omega_i)\Exp(\bm\tau_i))=\bm\omega_i+\bm\tau_i
+O(\|\bm\omega_i\|\|\bm\tau_i\|)$. Substituting into
\eqref{eq:onestep},
\begin{equation}\label{eq:linrec}
\hspace{-2pt}\bm{\omega}_{\mathcal F}(k{+}1)\,{=}\,
\bigl(
\bm{I}{-}\alpha\hat{\bm L}_{\mathrm g}(k){\otimes}\bm I_6
\bigr)
\bm{\omega}_{\mathcal F}(k)
{+}\alpha\,\bm g_{\mathcal F}(k)
{+}\bm h(k),
\end{equation}
with
$[\bm g_{\mathcal F}]_i=\sum_{j}w_{ij}\tilde{\bm e}_{ij}/(w_{ii}+d_i^w)$,
$\|\bm g_{\mathcal F}\|\le C_e\varepsilon_*$, and
$\|\bm h\|\le C_1(a_k+\varepsilon_*)^2$.

\emph{Step 2 (contraction of the linear part).}
By (a) and (d), $\hat{\bm L}_{\mathrm g}$ is similar to the symmetric
positive definite
$\bm\Gamma_{w,\mathcal F}^{1/2}\bm L_{w,\mathrm g}\bm\Gamma_{w,\mathcal F}^{1/2}$,
so the linear part of \eqref{eq:linrec} has induced norm at most
$\rho^\star$ in the time-$k$ norm $\|\cdot\|_{\bm M(k)}$, and (f)
transfers the estimate to the time-$(k{+}1)$ norm with factor $\chi$.
Taking norms in \eqref{eq:linrec} therefore gives, whenever
$a_k,\varepsilon_*\le r_0$,
\begin{equation}\label{eq:scalar}
  a_{k+1}\le q\,a_k+b\,\varepsilon_*+c\,(a_k+\varepsilon_*)^{2},
\end{equation}
where $b,c$ absorb $\chi$, $\alpha C_e$, $C_1$, and norm equivalence.

\emph{Step 3 (invariant neighborhood).}
For $0\le a_k,\varepsilon_*\le r$,
$(a_k+\varepsilon_*)^{2}\le 3r\,a_k+r\,\varepsilon_*$, so
\eqref{eq:scalar} and $cr\le(1-q)/6$ give
$a_{k+1}\le(q+3cr)\,a_k+(b+cr)\,\varepsilon_*
\le\bar q\,a_k+B\varepsilon_*\le\bar q\,r+(1-\bar q)\,r=r$
by \eqref{eq:smallness}. Induction from $a_0\le r$ gives (i) and
validates Steps~1--2 for all $k$.

\emph{Step 4 (limits).}
Iterating $a_{k+1}\le\bar q\,a_k+B\varepsilon_*$ gives
\eqref{eq:contraction}; squaring bounds $\mathcal D$, and $V\le C''\mathcal D$ in the
neighborhood for a constant $C''$ (Step~1 with $\bm e_{ij}=\bm 0$)
bounds $V$.
\end{proof}

\begin{remark}[Implementation and rate interpretation]
\label{rmk:assumptions}
The shared weights (line~\ref{ln:weights}) enforce the symmetry in
(d). Reciprocal-link fusion (line~\ref{ln:fuse}) is not required by
Theorem~\ref{thm:consensus}, which permits a bounded error on each
directed edge: it removes the mismatch between the two directions of
a link, which otherwise enters $\bm g_{\mathcal F}$ and can be
amplified by up to $1/\lambda_{\mathrm g}^{\star}$ at the fixed point
of the linear part of \eqref{eq:linrec}, but it neither enforces cycle consistency nor
removes link errors accumulated along paths to the anchor. Once
all followers are initialized (line~\ref{ln:treeinit}),
$\mathcal N_i^{+}=\mathcal N_i$ and Theorem~\ref{thm:consensus}
applies; \eqref{eq:smallness} holds only for small enough composed errors.
For fixed weights the linearized error-retention factor is
$\rho_{\mathrm{lin}}:=\max_{\lambda\in\sigma(\hat{\bm L}_{\mathrm g})}|1-\alpha\lambda|$:
on the leader-centered star with $w_{ii}=w_{i1}$ and $\alpha=1$ it
equals $\tfrac12$ for any $N$, and on a uniformly weighted chain
anchored at an endpoint the gap $1-\rho_{\mathrm{lin}}$ decreases as
$N^{-2}$. These local rates are sharper than the conservative bound
$\bar q$ and do not certify arbitrary initializations.\looseness=-1
\end{remark}

\section{Experimental Evaluation}\label{sec:experiments}
The evaluation combines 45 live hardware flights across nine
scenarios, controlled drift and noise replays of the recorded logs,
and simulation; the drift-state model and the reciprocal-link
consensus refinement are assessed separately.

\begin{figure}[t]
  \centering
  \includegraphics[trim={0 2cm 0 7cm},clip,width=\linewidth]{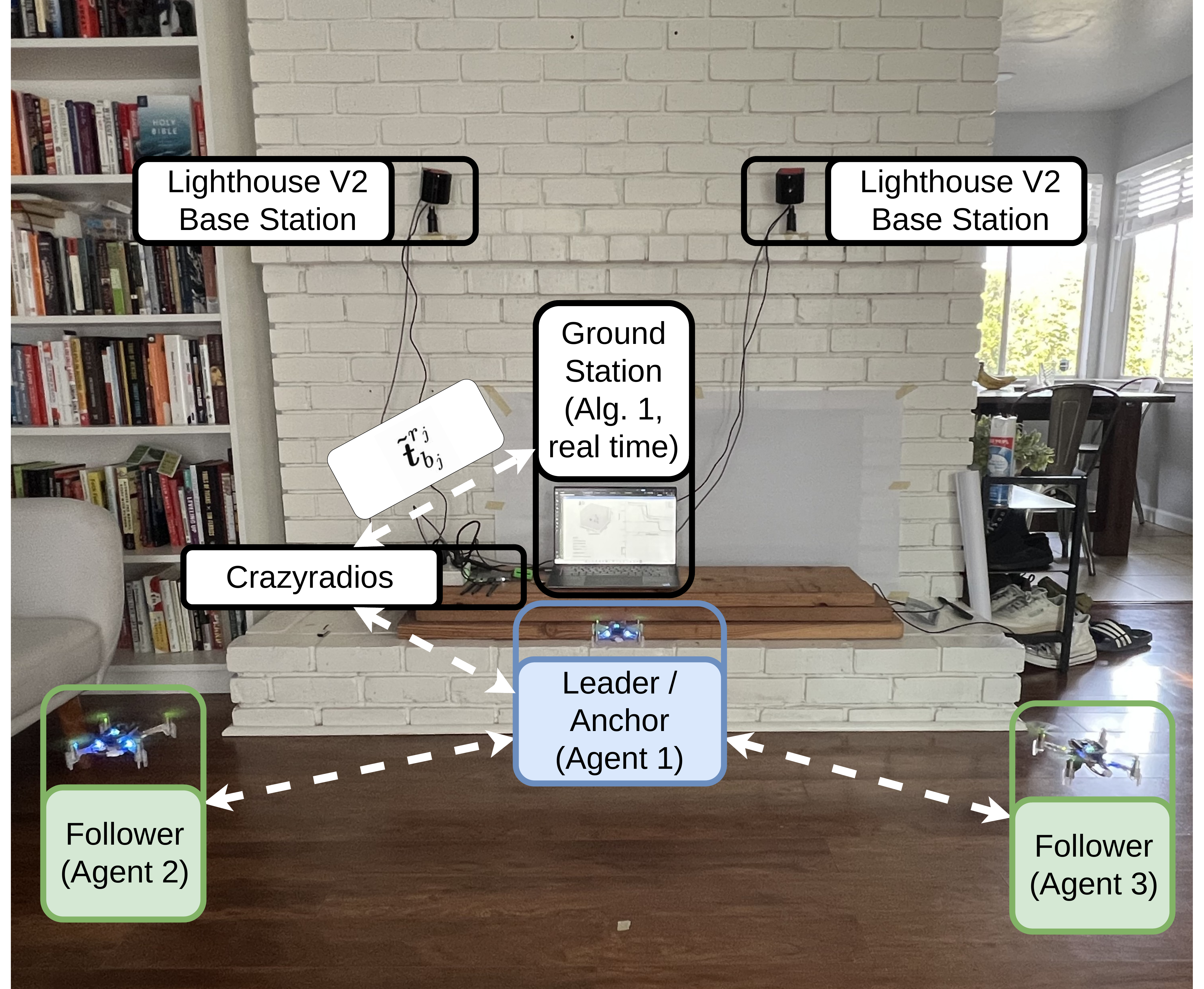}
  \caption{Platform: three Crazyflie~2.1+ nano-quadrotors (anchor,
  agent~1; followers, agents~2 and~3) in the Lighthouse~V2 volume;
  Crazyradios stream the self-reports $\tjt$ to the ground station,
  which synthesizes $\bm z_{ij}$ and runs the estimator;
  dashed arrows: star-topology information flow.}
  \label{fig:hardware}
\end{figure}

\begin{table*}[t]
\centering
\caption{Steady-state RMSE of the follower common-frame estimates
over activation-aligned windows (mean $\pm$ std over 5 flights: live
flights and, in the last two columns, the same logs replayed with
reciprocal-link fusion).}

\label{tab:regimes}
\scriptsize
\setlength{\tabcolsep}{2.5pt}
\renewcommand{\arraystretch}{0.95}
\begin{tabular}{clcccclcc}
\toprule
 & & \multicolumn{4}{c}{Without reciprocal link} & & \multicolumn{2}{c}{With reciprocal link (Alg.~\ref{alg:main})} \\
\cmidrule(lr){3-6}\cmidrule(lr){8-9}
 & & \multicolumn{2}{c}{Translation RMSE (m)} & \multicolumn{2}{c}{Rotation RMSE (rad)} & & \multicolumn{2}{c}{Translation RMSE (m)} \\
\cmidrule(lr){3-4}\cmidrule(lr){5-6}\cmidrule(lr){8-9}
Scenario & Initial headings / excitation & Follower 1 & Follower 2 & Follower 1 & Follower 2 & Regime & Follower 1 & Follower 2 \\
\midrule
1 & offset; rich 3-D translation      & $0.0599\pm0.0029$ & $0.0457\pm0.0016$ & $0.0370\pm0.0039$ & $0.0550\pm0.0031$ & accurate & $0.0246\pm0.0012$ & $0.0383\pm0.0008$ \\
2 & offset; stationary, no motion     & $0.5614\pm0.0697$ & $0.7798\pm0.0549$ & $1.4508\pm0.1332$ & $2.1108\pm0.1225$ & failure  & $0.4453\pm0.0128$ & $0.4323\pm0.0219$ \\
3 & offset; hover hold                & $0.2238\pm0.0887$ & $0.4498\pm0.1391$ & $0.5966\pm0.1903$ & $1.0868\pm0.3553$ & degraded & $0.1383\pm0.0418$ & $0.2750\pm0.0722$ \\
4 & offset; followers-only motion     & $0.3371\pm0.0479$ & $0.5458\pm0.0675$ & $0.8672\pm0.1139$ & $1.2922\pm0.2082$ & degraded & $0.2046\pm0.0256$ & $0.3226\pm0.0378$ \\
5 & offset; brief motion pre burn-in  & $0.0616\pm0.0185$ & $0.1299\pm0.0881$ & $0.1690\pm0.0904$ & $0.3148\pm0.1884$ & boundary & $0.0385\pm0.0137$ & $0.0971\pm0.0398$ \\
6 & offset; brief motion post burn-in & $0.0694\pm0.0156$ & $0.1858\pm0.0733$ & $0.1662\pm0.0792$ & $0.3573\pm0.1880$ & boundary & $0.0604\pm0.0134$ & $0.1095\pm0.0335$ \\
7 & aligned; hover hold               & $0.0757\pm0.0118$ & $0.0637\pm0.0097$ & $0.0310\pm0.0176$ & $0.0307\pm0.0130$ & accurate & $0.0745\pm0.0065$ & $0.0596\pm0.0042$ \\
8 & offset; synchronized $360^{\circ}$  & $0.2065\pm0.0705$ & $0.4850\pm0.1191$ & $0.5365\pm0.1535$ & $1.0380\pm0.2629$ & degraded & $0.1340\pm0.0388$ & $0.2906\pm0.0714$ \\
9 & aligned; synchronized $360^{\circ}$ & $0.0810\pm0.0073$ & $0.0578\pm0.0039$ & $0.0319\pm0.0053$ & $0.0266\pm0.0062$ & accurate & $0.0805\pm0.0045$ & $0.0572\pm0.0049$ \\
\bottomrule
\end{tabular}
\vspace{-15pt}
\end{table*}

\subsection{Platform, Scope, and Metrics}\label{sec:setup}

The testbed comprises three Bitcraze Crazyflie~2.1+
nano-quadrotors equipped with Lighthouse
positioning decks and communicating with a ground workstation through
Crazyradio (Fig.~\ref{fig:hardware}). The
communication graph is a star with one leader acting as
the common-frame anchor and two followers. The
consensus stage uses uniform weights
($w_{ii}\,{=}\,w_{i1}$, i.e., $f\,{\equiv}\,\mathrm{const}$;
Remark~\ref{rmk:assumptions}).
Each of the 45 flights is evaluated in two configurations on
identical data: as flown in real time, with directed edge estimates
($\hat F_{ij}=\Trrhat$), and replayed with the reciprocal link of
Algorithm~\ref{alg:main} (Sec.~\ref{sec:regimes}), which separates the
contribution of link fusion from that of the state model.

Telemetry is received at $10$\,Hz, and the estimator is stepped at a
realized rate of $2.7$\,Hz (its computation takes about
$1$\,ms per step); consensus begins after
$K_{\mathrm b}\,{=}\,50$ estimator iterations (${\approx}18$\,s).
The filter uses $\Rm\,{=}\,\sigma_z^{2}\bm I_3$ with
$\sigma_z\,{=}\,0.10$\,m. Process noise is applied per step with
standard deviations $10^{-4}$\,rad and $10^{-4}$\,m on the transform
blocks and $3.2\times10^{-3}$\,m on the bias; the resulting smoothing ratio
$\sigma_z/\sigma_{Q^{\delta}}\,{\approx}\,31$ is consistent with the ${\approx}11$\,s
bias-tracking constant observed in Sec.~\ref{sec:driftinj}. The
prior $\bm P(0)$ has standard deviations $1$\,rad, $1.0$\,m, and
$0.32$\,m on the rotation, translation, and bias blocks, and the
step size is $\alpha=1$. All parameters are fixed across the
nine scenarios and all replays, except in the identified
process- and measurement-noise sensitivity cases. All flights are
open loop with respect to the estimate, so the logs can be replayed
under controlled drift and noise perturbations.

The hardware campaign comprises nine scenarios, each flown five times
from the same start poses (leader centered, followers to either
side as in Fig.~\ref{fig:hardware}). The followers begin with initial
heading offsets of $+90^{\circ}$ and $-135^{\circ}$ in the
offset-start scenarios and aligned headings otherwise
(Table~\ref{tab:regimes}).

Inter-agent measurements $\bm z_{ij}$ are synthesized from Lighthouse
poses with controlled additive noise, and Lighthouse provides ground
truth, so the experiments validate the estimator's real-time
behavior, its excitation and alignment regimes, and the drift
mechanism independently of the relative-sensing modality; they
do not validate an independent onboard relative sensor or naturally
drifting odometry.\looseness=-1

In the recorded runs $X_1$ is initialized
from the leader's Lighthouse pose, so the common frame is the
Lighthouse frame and follower estimates are compared directly to
Lighthouse-derived truth. Anchoring fixes only the reporting gauge: a
re-anchoring check ($X_1\equiv\bm{I}_4$ plus one post-hoc $\SE(3)$
alignment) changes rotation errors by $\le0.02$\,rad in every
scenario and translation errors by millimeters in the accurate
regime. In rotation-failure regimes the
translation metric also reflects rotation error through the lever arm
to the origin, so those entries are conservative.
The metrics are steady-state translation and rotation RMSE of the follower common-frame estimates over activation-aligned windows.
The supplementary video, which explains the method and shows representative runs, is available at \url{https://vimeo.com/sfarzan/ral2027}, and the code is available at \\ \url{https://github.com/sfarzan/drift-aware-cooperative-localization}.

\subsection{Baseline Comparison}\label{sec:baseline}
The recorded self-reports are produced by the Lighthouse-fed
onboard estimator and contain no odometric drift for a
baseline to absorb, so the comparison runs in a simulation
faithful to the testbed: a five-seed Monte Carlo flying the hardware
flight plans reproduces the Scenario~1 hardware accuracy within one
to two combined standard deviations. Into this verified
simulation a
random-walk odometric bias sized to optical-flow odometry drift (mean
accumulation ${\approx}0.13$\,m over the $55$\,s run) is injected
into the agents' reported odometry, and the Monte Carlo is repeated
through three estimators, scored with the same common-frame
translation RMSE (identical frame conventions, alignment, windows,
and aggregation): (i) the Euclidean baseline of Remark~\ref{rmk:baselinefilter},
(ii) the $\SE(3)$ EKF and logarithmic consensus \emph{without the drift
state} (the no-drift variant), with the transform process noise
of the full method, and (iii) the full method.
After activation the common-frame translation errors of the baseline
and of the no-drift variant climb along the injected drift to its
${\approx}0.13$\,m end level; (ii) and (iii) differ only in the
drift state, so in this test the manifold update and the small
transform process noise do not by themselves keep the common-frame
error from following the drift (Sec.~\ref{sec:driftinj} separates
their roles).
This is consistent with
Theorem~\ref{thm:consensus}(iii): without the drift state the
per-edge error $\varepsilon_*$ grows along the injected drift, and
the consensus error bound grows with it.
The full
method holds its drift-free level with
stationary error while its bias estimate tracks the injection:
$0.032$\,m without and $0.036$\,m with drift for
Algorithm~\ref{alg:main} (${\approx}0.055$\,m with directed links in both cases).\looseness=-1

\subsection{Hardware-Log Replays: Drift Injection and Noise}\label{sec:driftinj}
\begin{figure}[t]
  \centering
  \includegraphics[trim={0 3pt 0 0},clip,width=0.8\linewidth]{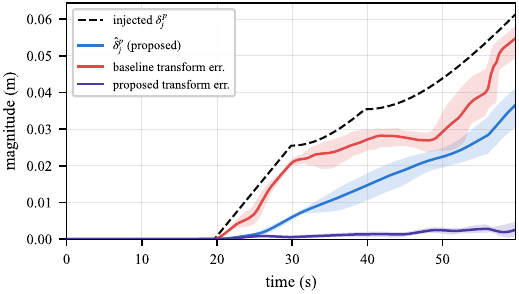}
  \caption{Drift injection on the Scenario~1 hardware logs (mean and
  spread over two edges and five flights): the proposed filter tracks
  the injected ramp in its bias state and keeps the inter-frame
  transform nearly stationary, whereas the Euclidean baseline absorbs
  most of the ramp into the transform.}
  \label{fig:driftinj}
\end{figure}

The replay results (Fig.~\ref{fig:driftinj}) directly demonstrate the intended separation of
static geometry and dynamic drift. The proposed filter assigns the
injected ramp ($0.25$\,cm/s over the last $40$\,s of each log,
the axis changing every $10$\,s: ${\approx}0.10$\,m of accumulated
path, $0.062$\,m net) primarily to its bias state and limits the maximum
transform displacement to $3.5\pm0.5$\,mm, whereas the Euclidean
baseline absorbs nearly the full ramp,
reaching $55\pm3$\,mm: for the tested ramp, the state decomposition
reduces drift-induced transform corruption by approximately
$15\times$. The bias estimate tracks the ramp with an approximately
$11$\,s time constant and a steady tracking error of $2.7\pm0.5$\,cm,
determined in part by the selected $\bm Q^\delta$: a finite
tracking lag coexists with a nearly stationary frame estimate.

Real optical-flow drift is not a smooth random walk: it jumps
when the camera loses texture and grows with velocity and tilt.
Table~\ref{tab:mismatch} therefore repeats the protocol of
Fig.~\ref{fig:driftinj} (same logs, edges, and filter parameters)
with controlled stress profiles that violate \eqref{eq:biaswalk}:
three jumps of $2$--$5$\,cm at random times; increments proportional
to the recorded horizontal velocity ($\kappa=5\%$) or tilt angle;
and a heavy-tailed random walk, with Student's $t$-distributed
increments ($\nu=3$ degrees of freedom) added to a $0.25$\,cm/s
drift, at the nominal increment standard deviation and at ten times
that value, each paired with a Gaussian walk driven by the same
random numbers.

The velocity-proportional and
tenfold cases are not path-matched to the ramp. Over the nominal-tuning rows of
Table~\ref{tab:mismatch} the proposed filter's
mean maximum transform displacement is $1.4$--$10.3$\,mm against
$37$--$129$\,mm for the baseline, a mean paired ratio of
$13$--$27\times$. The Gaussian controls give $5.9$ and $11.2$\,mm, so
the two tested tail shapes behave alike; this does not establish
insensitivity to arbitrary outliers. The margin is most sensitive to
$\bm Q^{\delta}$: a tenfold smaller value slows the bias state and
leaves $8\times$, the smallest margin observed, whereas a tenfold
larger value gives $51\times$ for this ramp at the price of a noisier
bias state (by the steady-state filter scaling, time constant
${\approx}11$\,s to ${\approx}3.5$\,s and standard deviation
$1.8\times$ larger).\looseness=-1

Replaying the same ramp through intermediate filter variants shows
why the constant transform and the drift state are used together. At the baseline's
transform process noise, the
Euclidean baseline, the bias-free manifold filter, and the
drift-augmented manifold filter displace the transform by $55.1$,
$55.9$, and $55.3$\,mm: the inflated noise lets the transform absorb
the drift before the drift state can. At the proposed $10^{-4}$, the
bias-free and drift-augmented filters give $11.3$ and $3.5$\,mm:
small transform process noise provides ${\approx}4.9\times$ and the
drift state a further ${\approx}3.2\times$ while explicitly
estimating the drift. This ramp begins after the per-edge filters
have converged and is scored per edge, whereas in
Sec.~\ref{sec:baseline} every agent drifts throughout the run and the
common-frame error is scored, so the two bias-free results are not
directly comparable.\looseness=-1

Noise added to $\bm z_{ij}$ increases both translation and rotation
error with its magnitude: at $\sigma=0.10$\,m the two followers
reach translation RMSEs of $0.093\pm0.027$\,m and
$0.12\pm0.11$\,m, and $0.14$ and $0.18$\,m at $\sigma=0.20$\,m; across all
nine scenarios, $\sigma=0.10$\,m preserves the regime ordering.

\begin{table}[t]
\centering
\caption{Drift-model mismatch on the Scenario-1 logs (mean $\pm$
std over 5 flights $\times$ 2 edges): path/net drift, maximum
transform displacement (proposed, baseline), paired ratio b./p., and
last-$10$-s drift-tracking error, in mm; last two rows vary
$\bm Q^{\delta}$.}
\label{tab:mismatch}
\scriptsize
\setlength{\tabcolsep}{1.8pt}
\renewcommand{\arraystretch}{0.95}
\begin{tabular}{lcccrc}
\toprule
Injected drift & \makecell{Path/\\net} & \makecell{Displ.\\prop.} & \makecell{Displ.\\basel.} & \makecell{Ratio\\b./p.} & \makecell{Track.\\error} \\
\midrule
Ramp (Fig.~\ref{fig:driftinj})            & 101/62  & $3.5\pm0.5$  & $55.1\pm3.2$   & $15.9\pm1.9$ & 27.3 \\
Step/burst, $3\times2$--$5$\,cm           & 108/59  & $4.4\pm1.4$  & $62.2\pm25.0$  & $14.2\pm4.1$ & 24.1 \\
Velocity-prop., $\kappa{=}0.05$           & 199/29  & $1.4\pm0.4$  & $37.2\pm9.1$   & $27.4\pm6.8$ & 9.7 \\
Tilt-correlated                           & 100/100 & $6.7\pm0.8$  & $96.5\pm8.8$   & $14.7\pm2.0$ & 37.4 \\
Heavy-tailed walk ($t_{3}$)               & 129/104 & $5.9\pm1.4$  & $96.4\pm4.5$   & $17.1\pm3.3$ & 44.1 \\
Heavy-tailed, $10\times$ std              & 760/132 & $10.3\pm3.6$ & $128.5\pm36.5$ & $13.1\pm2.7$ & 62.1 \\
Ramp, $\bm Q^{\delta}\times0.1$           & 101/62  & $7.6\pm2.9$  & $55.1\pm3.2$   & $8.2\pm2.8$  & 46.6 \\
Ramp, $\bm Q^{\delta}\times10$            & 101/62  & $1.1\pm0.2$  & $55.1\pm3.2$   & $51.2\pm7.0$ & 10.1 \\
\bottomrule
\end{tabular}
\end{table}

\begin{figure*}[t]
  \centering
  \vspace{-10pt}
  \includegraphics[trim={0 8pt 0 0},clip,width=0.9\textwidth]{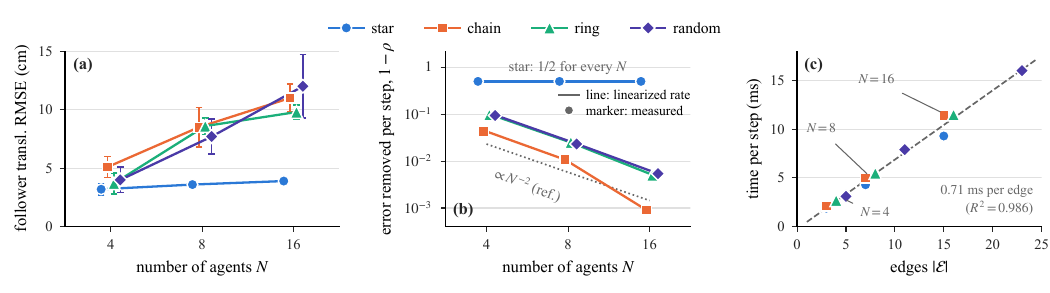}
  \caption{Scalability in simulation, $N=4$, $8$, $16$ on four
    topologies, five seeds per cell, Algorithm~\ref{alg:main} in full with
    injected drift. (a)~Follower translation RMSE over the $30$ steps
    before landing (mean $\pm$ std over seeds). (b)~Fraction of the follower error removed per
    consensus step: linearized rate $1-\rho_{\mathrm{lin}}$ of
    Remark~\ref{rmk:assumptions} (lines) versus measurement
    (markers); dotted: uniform-weight $N^{-2}$ reference. (c)~Wall-clock time per step
    versus edge count with the linear fit.}
  \label{fig:scal}
  \vspace{-12pt}
\end{figure*}

\vspace{-5pt}
\subsection{Hardware Regimes Across Nine Scenarios}\label{sec:regimes}
Three practical regimes and two boundary cases emerge in the live
campaign (Table~\ref{tab:regimes}), consistent with the analysis.

\emph{Accurate:}
Scenario~1 demonstrates data-driven recovery, as rich translational
excitation enables convergence despite offset initial headings,
yielding $0.046$--$0.060$\,m translation error
($0.025$--$0.038$\,m with the reciprocal link) and
$2.1^{\circ}$--$3.2^{\circ}$ rotation error. Scenarios~7 and~9
demonstrate prior-preserving operation: aligned initialization starts
the estimator near the true alignment, so it retains low error
despite modest excitation. A component of the residual translation
floor is set by the unobservable translation-bias gauge and
therefore by the prior, which deposits a fixed fraction
$\sigma_{\delta}^{2}(0)/\bigl(\sigma_{p}^{2}(0)+\sigma_{\delta}^{2}(0)\bigr)
\approx 1/11$ of each initial transform translation error into the
gauge direction of Theorem~\ref{thm:obs}(i), where no measurement
corrects it; measurement error and finite-window conditioning
contribute the rest.\looseness=-1

\emph{Degraded:} Offset initial headings combined with weak or
non-differential excitation (hover-only Scenario~3, follower-only
Scenario~4, synchronized-rotation Scenario~8) converge to biased
fixed points, with errors of $0.21$--$0.55$\,m and
$31$--$74^{\circ}$. The controlled pair Scenarios~8 versus~9 is
decisive: the command lists are identical, a synchronized
$360^{\circ}$ yaw sweep that provides no useful translational
excitation, so the aligned initialization is the only reason
Scenario~9 retains low error, and the final yaw error drops from
$39.7\pm17.6^{\circ}$ to $1.2\pm0.5^{\circ}$.
Common-mode rotation contributes no differential information,
consistent with the structure of \eqref{eq:H}.\looseness=-1

\emph{Failure:} With no motion at all (stationary Scenario~2), the
regressor differences vanish ($r=0$), the quotient rank collapses to
$3$ of $6$, and errors reach $0.56$--$0.78$\,m and
$83$--$121^{\circ}$.\looseness=-1

The covariance flags gross loss of observability
($\operatorname{tr}(\bm P)$ is four to five times larger in the
stationary scenario) but stays overconfident in the weakly excited
offset-start scenarios, so downstream decisions should use the
quotient conditioning indicator $\mu_K$ of
Remark~\ref{rmk:gramian} together with it.

\emph{Boundary:} Brief motion \emph{before}
activation (Scenario~5) brings follower~1 to the Scenario-1
translation error but leaves follower~2 at $0.13$\,m (rotation
$0.17$ and $0.31$\,rad); \emph{after} activation
(Scenario~6), translation errors are $0.07$ and
$0.19$\,m.

Replaying all 45 logs with reciprocal-link fusion and every
parameter unchanged gives the last two columns of
Table~\ref{tab:regimes}; an as-flown replay first reproduces the live
table within one standard deviation in every cell (worst $7$\,mm,
$0.009$\,rad).
Relative to that replay, translation improves in all
18 cells of Table~\ref{tab:regimes} (nine scenarios, two followers;
mean $-0.086$\,m; 16 by more than two standard errors) and for 82 of
the 90 per-flight follower errors (45 flights, two followers), the
exceptions being at most $7.4$\,mm worse;
rotation improves in 16 of the 18 cells (mean $-0.15$\,rad; exceptions: the failed
stationary scenario). The two followers of a flight are not independent, so these counts are descriptive. Every row keeps its regime:
fusion improves the estimates but does not restore missing
excitation.

\vspace{-5pt}
\subsection{Scalability and Non-Star Topologies}\label{sec:scalability}
To examine Theorem~\ref{thm:consensus} beyond a three-agent star,
the simulation of Sec.~\ref{sec:baseline} is run with $N=4$, $8$, and $16$
agents on a star, a chain anchored at an endpoint, a
ring, and a random connected graph, five seeds each, with and without
the random-walk drift of Sec.~\ref{sec:baseline}, filter parameters as
in Sec.~\ref{sec:setup}, Algorithm~\ref{alg:main} in full with
information weights, and
initial headings within $135^{\circ}$ of each other (an experimental
range, not a certified basin). Fig.~\ref{fig:scal} separates three
outcomes. \\
\emph{Accuracy:} follower translation RMSE over the $30$ steps before
landing is
$3$--$4$\,cm on every star, and $3$--$5$\,cm at $N=4$ and
$10$--$12$\,cm at $N=16$ on the other graphs (rotation
$0.03$--$0.16$\,rad), with injected drift adding at most $1$\,cm. The
error grows with $N$ on the non-star graphs, as the
graph-dependent bound of Theorem~\ref{thm:consensus}(iii) allows.
Reciprocal-link fusion lowers the 16-agent chain's RMSE from $0.366$
to $0.110$\,m relative to shared weights and tree initialization
alone; it reduces the error floor but does not eliminate accumulated
link error. \\
\emph{Rate:} the measured error removal per
step agrees with the linearized prediction
$1-\rho_{\mathrm{lin}}$ at the evaluated weights in all twelve cells
(gap ratio $0.952$--$1.006$): $\tfrac12$ on the star for every $N$,
and much slower on chains, which is why the 16-agent non-star rates
are measured over a 10-minute hover extension (after which those
errors are $0.11$--$0.14$\,m). \\
\emph{Cost:} single-threaded computation per
step is linear in the edge count ($0.71$\,ms per edge,
$R^{2}=0.986$) with no measurable term in $N$; this is computation,
not radio throughput, and convergence time remains topology
dependent.

\vspace{-2pt}
\section{Conclusion}\label{sec:conclusion}
This work introduced a drift-aware cooperative localization method
that separates static inter-frame geometry from dynamic translational
odometry error: a drift-augmented estimator on $\SE(3)\times\R^{3}$,
a weighted logarithmic consensus on $\SE(3)$, an observability
analysis identifying the exact translation--bias gauge, and a
windowed quotient Gramian for online reliability assessment.
Experiments with three
Crazyflie nano-quadrotors demonstrated accurate real-time
common-frame recovery; drift-injection replays showed
${\approx}15\times$ less transform displacement than the Euclidean
baseline for a ramp and $13$--$27\times$ across drift profiles that
violate the filter's model; and simulations with up to 16 agents
matched the predicted local consensus rate, with topology-dependent
accuracy.

Future work will consider
correlation-aware multi-edge fusion, time-varying communication
graphs,
naturally drifting onboard (optical-flow) odometry,
and independent onboard relative sensing.

\bibliographystyle{IEEEtran}
\bibliography{ral_references}

\end{document}